%% file: main_full.tex
\pdfoutput=1
\documentclass{article}
\usepackage[preprint]{neurips_2026}
\makeatletter\renewcommand{\@notice}{}\makeatother
\usepackage[utf8]{inputenc}
\usepackage[T1]{fontenc}
\usepackage{hyperref}
\usepackage{url}
\usepackage{booktabs}
\usepackage{amsfonts}
\usepackage{nicefrac}
\usepackage{microtype}
\usepackage{xcolor}
\usepackage{amsmath,graphicx}
\graphicspath{{figures/}}
\usepackage{colortbl}
\usepackage{multirow}
\newcommand{\dtw}{DTW}
\newcommand{\pajpe}{DTW-PA-JPE}
\newcommand{\jpe}{DTW-JPE}
\newcommand{\unisign}{Uni-Sign}
\newcommand{\bt}{BT}

\title{Auditing the Evaluation of Sign Language Production\\with Known-Content Controls}
\author{%
  Anton Pelykh \quad Ozge Mercanoglu Sincan \quad Richard Bowden\\
  Centre for Vision, Speech and Signal Processing, University of Surrey, Guildford, UK\\
  \texttt{\{a.pelykh,o.mercanoglusincan,r.bowden\}@surrey.ac.uk}}

\begin{document}
\maketitle

\begin{abstract}
\input{sections/0_abstract}
\end{abstract}

\input{sections/1_introduction}
\input{sections/2_audit_design}
\input{sections/3_audit_results}
\input{sections/4_proposed_protocol}

\bibliographystyle{plainnat}
\bibliography{references}

\clearpage
\appendix
\setcounter{table}{0}\setcounter{figure}{0}
\renewcommand{\thetable}{A\arabic{table}}\renewcommand{\thefigure}{A\arabic{figure}}
\begin{center}
    \rule{\linewidth}{0.8pt}\\[0.8em]
    {\Large\bfseries Appendix}\\[0.4em]
\end{center}

\input{sections/A_related}
\input{sections/A_details}
\input{sections/A_full}
\input{sections/A_soke}
\input{sections/A_fromscratch}
\input{sections/A_h2s}
\input{sections/A_supplementary}
\input{sections/A_qualitative}
\input{sections/A_limitations}
\input{sections/A_acknowledgements}

\end{document}

%% file: sections/0_abstract.tex
Sign language is a dense temporal signal which carries meaning through the coordinated movement of hands, face and body. This makes the performance of sign language production (SLP) models difficult to evaluate. In the literature, it is typically measured in two ways: a distance between the generated motion and a reference sequence, and the ability of a sign language translation model to recover the intended sentence from the generated motion, known as back-translation.
Both numbers are reported and compared as absolute scores, yet neither is anchored, as nothing in the protocol tells the reader which values indicate learnt signing and which indicate none.
We audit what these numbers can and cannot tell us about a model's ability to sign. Using negative, graded and positive controls, signals whose linguistic content is known by construction, we measure what the current protocol awards to each, and find that the gains reported by recent approaches are difficult to interpret.
We investigate two state-of-the-art SLP models and show that competitive scores can come from outputs that do not necessarily carry the intended content. We propose a protocol that reports every score next to the scores of these controls and measures content with a shared translation model, turning quantitative evaluation into more concrete evidence of what an SLP model has actually learnt.

%% file: sections/1_introduction.tex
\section{Introduction}

Sign language production (SLP) aims to generate motion corresponding to a spoken-language sentence, typically as a sequence of articulated poses covering body, hands and face~\cite{ham2pose2023,soke2025,madis2026,signspark2026}. The output is a multi-channel temporal signal whose meaning lies in the coordination and timing of its channels, and the field has settled on two main ways to evaluate it. The first compares the generated motion to a reference version of the same sentence. The two sequences are aligned in time with Dynamic Time Warping (DTW)~\cite{dtw1978} and the remaining distance between corresponding joints is reported~\cite{ham2pose2023,soke2025}. The second, back-translation (\bt)~\cite{progressive2020}, runs the generated motion through a sign language translation model and scores the recovered text against the input sentence with machine-translation metrics. Every recent SLP paper reports one or both, and improvements in numbers are read as progress.

Both metrics inherit their own assumptions. A time-aligned distance was designed to compare two renditions of the same movement, so it cannot tell faithful signing from motion that merely stays close to the average pose of the reference.
\bt{} is typically built on a translation model that each production paper trains from scratch on a constrained number of samples. Such models perform poorly even on high-quality human signing and their score on the ground truth, which serves as the reference point for what the evaluated model can achieve, is rarely reported. As a result, \bt{} scores can be neither interpreted in absolute terms nor compared across studies.
In short, neither metric comes with a known floor or ceiling against which a reported number could be read.

In this work, we audit the current SLP evaluation protocol to understand what its numbers reveal about a model's ability to sign. We measure this with control signals whose linguistic content is known by construction: \emph{negative controls} carry no content (a static pose) or that of another sentence, \emph{positive controls} carry the intended content (the reference, another signer's rendition), and a \emph{graded control} interpolates between the two by keeping a known fraction of the reference motion. The negative controls quantify what the protocol awards in the absence of the intended signing. We evaluate them next to the two state-of-the-art SLP approaches, using both the standard DTW distances and a public, independently trained translation model.
We report three findings. On the body distance, a motionless pose can score as well as a state-of-the-art model, and as well as another signer performing the correct sentence. A shared high-performing translation model resolves this, telling the intended signing from its absence. Finally, one audited system also receives reference keyframes, and swapping its input sentence leaves its scores unchanged, so they do not show that the text was translated.

We make three contributions: (1) a set of negative, graded and positive controls that turn known but unquantified weaknesses of the current evaluation protocol into measured quantities; (2) a calibrated SLP evaluation protocol that reports each metric together with its measured anchors, negative-control floors alongside every distance and a ceiling for \bt{}, so that neither number is read in isolation; (3) shared tooling that makes results comparable across papers -- a public sign language translation model adopted for \bt{}, released adapters for the output representations in use, and code for the controls.

%% file: sections/2_audit_design.tex
\section{Audit Design}
\label{sec:method}

\paragraph{Metrics under audit.}\label{sec:protocol_audit}
An SLP system produces a pose sequence $\hat{x}$, here parameters of the SMPL-X body model~\cite{smplx2019}, given an input sentence $s$, and $\hat{x}$ is scored against a reference performance $x$ of $s$. The distance is computed after root alignment (\jpe{}) or after a per-frame Procrustes alignment (\pajpe{}), separately for body and hands, and it accumulates the joint error along the \dtw{} warping path. As such, its value grows with sequence length~\cite{soke2025}. It is $\min_{\pi}\sum_{(i,j)\in\pi}c(i,j)$ over warping paths $\pi$, where $c(i,j)$ is the Euclidean distance between frames $\hat{x}_i$ and $x_j$, averaged over their joints. Frame rate, output length, alignment joints, clip subset and joint space all influence the metric, so we fix them to the convention of~\cite{soke2025} (Appendix~\ref{app:details}). \bt{} maps $\hat{x}$ back into text with a sign language translation model and compares the result to $s$ with text-similarity metrics such as BLEU~\cite{bleu2002} or ROUGE~\cite{rouge2004}. The learnt metrics SiBLEU and SiCLIP~\cite{madis2026} are audited in the same way in Appendix~\ref{app:full}.

Neither metric is anchored, and each can award high scores to sequences without signing. The distance is a path sum, so it is lowest for motion that stays where the reference spends most of its time. Damping the motion, freezing the signer near the mean pose and shortening the output all lower it, and the warp absorbs timing errors. A translation model trained on a few thousand clips learns the phrasing of its corpus and produces plausible sentences even from motion that carries none.

\paragraph{Control signals.}\label{sec:baselines}
The \emph{floor} of a metric is what it awards to output that does not sign the target sentence. We measure it with controls whose content is known by construction (Table~\ref{tab:soke}). \emph{Negative controls} should score at the bottom of a metric of content: (1) the \emph{still pose} holds the mean pose of the reference clip; (2) the \emph{wrong sentence} is fluent signing of other content, the length-matched reference of an unrelated sentence. The \emph{graded control} is (3) the \emph{damped reference} $\tilde{x}_t=\bar{x}+\alpha(x_t-\bar{x})$, which keeps a fraction $\alpha$ of the movement around the per-clip mean $\bar{x}$ and so interpolates between the still pose ($\alpha{=}0$) and the reference ($\alpha{=}1$). \emph{Positive controls} should score at the top. They are the reference and (4) the \emph{other rendition} of the same sentence performed by another signer. These signals are recordings or transformations of the reference in SMPL-X parameter space, so each remains a plausible signer. The range of scores of the negative controls is the \emph{floor band} of a metric, an empirical property of that metric on a corpus and not a universal bound.

\paragraph{Shared translation model.}\label{sec:bt}
The \emph{ceiling} of a metric is what it awards to the reference itself. It is zero by construction for a distance and unknown for a learnt metric. A ceiling is comparable across papers only if everyone measures it with the same model. We propose that one public translation model is adopted for this purpose, with released weights, trained independently of the evaluated systems, and with a score on the corpus that can be reproduced. Between candidates, the better model is the one that separates the positive from the negative controls more widely. At present we use \unisign{}~\mbox{\cite{unisign2025}}, pre-trained at scale, with checkpoints for CSL-Daily~\mbox{\cite{zhou2021improving}}, How2Sign~\mbox{\cite{how2sign2021}} and OpenASL~\mbox{\cite{openasl2022}}. It consumes 2D whole-body keypoints~\mbox{\cite{cocowholebody2020}}, not body-model parameters, so we release a calibrated adapter from SMPL-X joints to these keypoints (Appendix~\ref{app:adapter}). The ceiling is the reference read through this adapter, reported next to every score.

%% file: sections/3_audit_results.tex
\section{Audit Results}
\label{sec:exp}
We audit SOKE~\cite{soke2025} and SignSparK~\cite{signspark2026}, two recently published SLP models, on the CSL-Daily test set. SOKE maps text to discrete tokens with a vector-quantised tokeniser and decodes them to SMPL-X. Its authors released only the tokeniser, so we re-implemented the full model without the retrieval module. It reaches a \pajpe{} of $6.03$ on the body and $1.55$ on the hands, against $6.24$ and $1.71$ reported for the full model (details in Appendix~\ref{app:soke}). SignSparK generates motion with flow matching conditioned on text and on sparse keyframes taken from the reference. We run the released weights with and without the keyframe condition. Each system is evaluated against the ground-truth data released by its authors (Table~\ref{tab:soke}), with 95\% bootstrap intervals over test clips (Appendix~\ref{app:details}).

\begin{table}[t]\centering\scriptsize\renewcommand{\arraystretch}{0.88}
{
\caption{Controls, systems and input interventions on CSL-Daily ($\pm$ half-width of the 95\% interval). Shaded cells mark controls without recoverable content that score better than the production model.}
\label{tab:soke}\input{tables/main_results}}
\end{table}

\begin{figure}[t]
    \centering\includegraphics[width=0.82\linewidth]{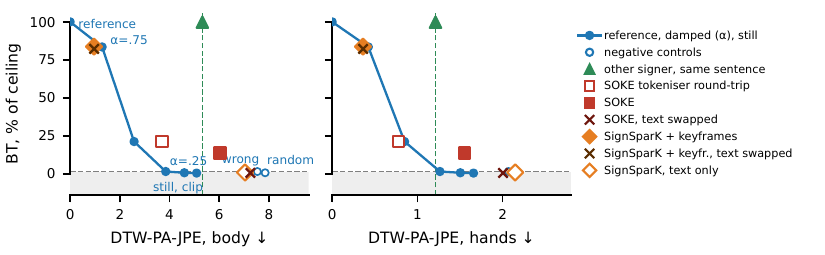}
    \caption{Controls, systems and interventions by distance (body left, hands right) and \bt{} as a fraction of the ceiling. The blue path is the damped reference, the grey band is the range of the negative controls and the dashed line is the error of another signer's rendition.}
    \label{fig:landscape}
\end{figure}

\paragraph{Metrics on the controls.}\label{sec:floors}
Table~\ref{tab:soke} and the blue path of Figure~\ref{fig:landscape} show that damping the reference towards its mean pose raises \pajpe{} monotonically from zero, but over a short range. A body frozen in its per-clip mean pose ends at $5.09$, below SOKE at $6.03$, and is closer to the reference than SOKE on $76\%$ of the clips. On the hands the frozen pose ($1.66$) does not reach SOKE ($1.55$); the quarter-amplitude reference beats it on body and hands. The wrong sentence scores worse than the still pose ($7.53$), and a correct rendition by another signer ($5.32$) no better than a frozen body. The span between right, absent and wrong content is therefore narrow, and systems and controls share it.

Despite small distance numbers, a translation model reads almost nothing from these controls. The still pose, the quarter-amplitude reference and the wrong sentence all score below $0.5$ BLEU-4 against a ceiling of $22.4$ (Table~\ref{tab:soke}, Figure~\ref{fig:landscape}). The frozen pose and the quarter-amplitude reference, which the distance ranks above SOKE, contain no sentence that the shared model recovers. The floor band is thus the distance's inability to separate amplitude from content. This disagreement runs both ways. The same sentence performed by another signer scores no better on the body distance than a still pose, yet back-translates at $100\%$ of the ceiling (Figure~\ref{fig:landscape}). The distance reports how closely one performance follows another, which a correct performance by another signer does not.

A self-trained \bt{} model cannot separate them either. Trained from scratch on How2Sign following~\cite{progressive2020}, it reaches $4.25$ BLEU-4 on the reference, a frozen body retains almost half of that, and retraining moves the control scores by a third of the range (Appendix~\ref{app:fromscratch}).

\paragraph{Metrics on the systems.}\label{sec:cases}
The reference encoded and decoded through SOKE's tokeniser, with no generation involved, obtains a better distance than SOKE, yet its \bt{} falls from $22.4$ to $4.8$. This round-trip is an empirical reference point for generators over these tokens, not a bound, because other token sequences could decode more legibly. SOKE reaches $3.0$ BLEU-4, above every negative control but $14\%$ of the ceiling. Its scores follow the sentence. With the input sentences permuted, \bt{} drops to $0.1$ and the distance rises from $6.03$ to $7.25$, near the wrong sentence. Therefore, SOKE conveys some of its sentence, though little of it, and the distance does not show this, as it places SOKE among the negative controls. During training, the distance keeps improving while outputs get shorter and \bt{} does not improve (Appendix~\ref{app:soke}). The standard protocol cannot tell progress in translation from content lost in the tokeniser or from a distance gained by moving less, while the anchored one can.

SignSparK accepts a keyframe condition taken from the reference along with the text. With $17\%$ of the reference frames as keyframes it scores better than the reference at $75\%$ amplitude on the distance and reaches $84\%$ of its \bt{} ceiling. With the keyframes removed, a mode included in its released training configuration, it scores worse than a frozen pose and is indistinguishable from the wrong sentence on every semantic axis. This agrees with the no-keyframe results row of the original paper. This shows dependence on the keyframes, not what the text contributes while they are present. To test the latter, we keep the reference keyframes and replace the sentence by that of another clip; the distance is unchanged ($0.96$ to $0.97$) and so is \bt{} against the original sentence ($15.8$ to $15.5$). In Figure~\ref{fig:landscape} the keyframe-conditioned output sits on the damping path, far closer to the reference than another human signing the same sentence. In the evaluated configuration the scores are carried by the keyframes. Both systems behave as designed, and the audit separates what a score owes to the sentence from what it owes to the representation or to the reference.

%% file: tables/main_results.tex
\begin{tabular}{@{}l@{\hskip 6pt}l@{\hskip 6pt}r@{\hskip 8pt}rr@{\hskip 10pt}rr@{}}
\toprule
 & & & \multicolumn{2}{c}{\pajpe{} $\downarrow$} & \multicolumn{2}{c}{\bt{} $\uparrow$} \\
Row & Class & len & body & hands & BLEU-4 & \% ceil. \\
\midrule
\multicolumn{7}{@{}l}{\emph{SOKE's fitting, $n{=}1{,}176$}} \\
reference & positive & 1.00 & 0.00 & 0.00 & 22.4{\tiny$\pm$1.2} & 100 \\
other rendition ($n{=}756$) & positive & 1.00 & 5.32{\tiny$\pm$0.16} & 1.21{\tiny$\pm$0.04} & 22.2{\tiny$\pm$1.5} & 100 \\
damped reference, $\alpha{=}0.75$ & graded & 1.00 & 1.29{\tiny$\pm$0.03} & 0.42{\tiny$\pm$0.01} & 18.7{\tiny$\pm$1.2} & 83 \\
damped reference, $\alpha{=}0.25$ & graded & 1.00 & \cellcolor{black!12}3.85{\tiny$\pm$0.10} & \cellcolor{black!12}1.26{\tiny$\pm$0.03} & 0.3{\tiny$\pm$0.1} & 1.5 \\
tokeniser round-trip of the reference & repr. & 1.00 & 3.69{\tiny$\pm$0.08} & 0.78{\tiny$\pm$0.02} & 4.8{\tiny$\pm$0.6} & 21 \\
\textbf{SOKE} & system & 0.87 & 6.03{\tiny$\pm$0.13} & 1.55{\tiny$\pm$0.04} & 3.0{\tiny$\pm$0.5} & 14 \\
SOKE, input sentence swapped & interv. & 0.87 & 7.25{\tiny$\pm$0.13} & 2.01{\tiny$\pm$0.03} & 0.1{\tiny$\pm$0.0} & 0.6 \\
still pose, per-clip mean & negative & 1.00 & \cellcolor{black!12}5.09{\tiny$\pm$0.13} & 1.66{\tiny$\pm$0.04} & 0.1{\tiny$\pm$0.0} & 0.5 \\
wrong sentence & negative & 1.00 & 7.53{\tiny$\pm$0.18} & 2.07{\tiny$\pm$0.05} & 0.3{\tiny$\pm$0.2} & 1.5 \\
\midrule
\multicolumn{7}{@{}l}{\emph{SignSparK's fitting, $n{=}1{,}162$}} \\
reference & positive & 1.00 & 0.00 & 0.00 & 18.9{\tiny$\pm$1.2} & 100 \\
other rendition ($n{=}746$) & positive & 1.00 & 5.35{\tiny$\pm$0.16} & 1.24{\tiny$\pm$0.04} & 18.7{\tiny$\pm$1.4} & 100 \\
damped reference, $\alpha{=}0.75$ & graded & 1.00 & 1.11{\tiny$\pm$0.03} & 0.36{\tiny$\pm$0.01} & 15.9{\tiny$\pm$1.1} & 84 \\
damped reference, $\alpha{=}0.25$ & graded & 1.00 & \cellcolor{black!12}3.55{\tiny$\pm$0.09} & \cellcolor{black!12}1.17{\tiny$\pm$0.03} & 0.5{\tiny$\pm$0.2} & 2.6 \\
\textbf{SignSparK, text + ref.\ keyframes} & system & 1.00 & 0.96{\tiny$\pm$0.03} & 0.36{\tiny$\pm$0.01} & 15.8{\tiny$\pm$1.1} & 84 \\
SignSparK, swapped text + ref.\ keyframes & interv. & 1.00 & 0.97{\tiny$\pm$0.03} & 0.36{\tiny$\pm$0.01} & 15.5{\tiny$\pm$1.0} & 82 \\
\textbf{SignSparK, text only} & system & 1.00 & 7.04{\tiny$\pm$0.16} & 2.15{\tiny$\pm$0.05} & 0.2{\tiny$\pm$0.1} & 0.9 \\
still pose, per-clip mean & negative & 1.00 & \cellcolor{black!12}4.76{\tiny$\pm$0.12} & \cellcolor{black!12}1.57{\tiny$\pm$0.04} & 0.2{\tiny$\pm$0.1} & 1.0 \\
wrong sentence & negative & 1.00 & 7.46{\tiny$\pm$0.18} & 2.12{\tiny$\pm$0.05} & 0.2{\tiny$\pm$0.1} & 1.0 \\
\bottomrule
\end{tabular}

%% file: sections/4_proposed_protocol.tex
\section{Proposed Protocol}
\label{sec:protocol}

\textbf{Reporting.} With every table, report (a) the still pose, (b) the reference at $25\%$ amplitude, (c) the wrong sentence and (d) the output-to-reference duration. Where the corpus offers several signers per sentence, add (e) the same sentence produced by another signer. For content, report (f) \bt{} scores from a shared public translation model, and (g) its ceiling, the score of the reference through the identical pipeline. Add (h) an intervention on the inputs: the system scored with its input sentences permuted across the test set, and with any auxiliary conditions removed. A self-trained translation model may be added but never used alone. A system that generates tokens or latents should also report the reference encoded and decoded by its own tokeniser, which shows what the representation alone loses.

\textbf{Reading.} The added rows are evidence for reading a score, not a verdict on a system. A \bt{} score within the range of (a)--(c) gives no evidence that the output conveys the sentence. This counts against the system only when the ceiling (g) is high, since a model that reads little from the reference will read little from any output. A \bt{} score above that range shows that the output carries part of the sentence; progress is its approach to (g), and (h) confirms that the content comes from the input sentence. A distance within or above the range of the negative controls is no evidence that the output signs the sentence. A distance far below it, closer to the reference than another signer (e), is closer than correct signing requires, and its cause, such as reference frames given as input, should be stated.

%% file: sections/A_related.tex
\section{Related work}
\label{app:related}

\paragraph{Sign language production.} Early neural SLP mapped text to 2D skeletal poses with autoregressive transformers~\cite{progressive2020} or from notation~\cite{ham2pose2023}. The field has since moved to 3D body-model outputs, with SMPL-X~\cite{smplx2019} fittings of large corpora~\cite{signavatars2024} and diffusion models that generate them from text~\cite{neuralsignactors2024}. Recent systems borrow their architectures from text-to-motion generation~\cite{humanml3d2022,t2mgpt2023,motiongpt2023}: SOKE~\cite{soke2025} quantises motion into discrete tokens with a decoupled vector-quantised tokeniser and generates them with a multilingual language model aided by retrieval, M3T~\cite{symeonidisherzig2026m3t} extends the multilingual setting, MaDiS~\cite{madis2026} replaces autoregressive decoding with a masked diffusion language model over the same token space, and SignSparK~\cite{signspark2026} generates hand, body and face motion with flow matching conditioned on text and sparse keyframes. All of these report their results on CSL-Daily~\cite{csldaily2021}, How2Sign~\cite{how2sign2021} or Phoenix, and all of them are ranked by the metrics this paper audits.

\paragraph{Evaluation of SLP.} Time-aligned pose distances were introduced with the first pose-based systems and popularised as DTW-MJE by~\cite{ham2pose2023}. SOKE~\cite{soke2025} fixed the current convention of body and hand DTW-JPE and DTW-PA-JPE against SMPL-X references with system-predicted durations. \bt{} was proposed in~\cite{progressive2020}, where a translation model trained on the production corpus reads the generated poses and BLEU and ROUGE are computed against the input text~\cite{sacrebleu2018}. Nearly every subsequent paper trains its own \bt{} model, so the ceilings of these models differ and are seldom reported, a limitation already noted in reviews of the field~\cite{gloss_free_slt_dtw}. MaDiS~\cite{madis2026} added two learnt metrics, SiBLEU over motion tokens and SiCLIP retrieval accuracy of a contrastive sign--text model. Text-to-motion generation faces a parallel problem with FID and R-precision computed by learnt feature extractors~\cite{humanml3d2022}, whose absolute values depend on the extractor and are not comparable across works. A complementary direction replaces text similarity with linguistic judgement. BackTranslation2.0~\cite{cory2026backtranslation20linguisticallymotivated} scores generated signing along grammatical correctness, phonological accuracy, motion fluency and generation fidelity, using a fixed pipeline of specialised tools whose evidence is cross-referenced by a language model and aggregated deterministically, and validates each dimension against deaf and hearing raters on British Sign Language. Such metrics are the alternative our audit motivates, and human judgement remains the reference that a learnt evaluator only approximates; here we measure the protocol in current use. Strong public sign language translation models such as \unisign{}~\cite{unisign2025}, pre-trained at scale and released with pose-only checkpoints on the standard corpora, make a shared \bt{} instrument possible for the first time. Our work uses one and measures what it, and the metrics before it, award to controls whose content is known.

%% file: sections/A_details.tex
{
\section{Evaluation details}
\label{app:details}

\paragraph{Data.} All main results are on the full CSL-Daily test split~\cite{zhou2021improving} at its native 30\,fps. SOKE and its controls are scored on the 1{,}176 test clips of SOKE's released SMPL-X fitting, with the reference prepared by SOKE's evaluation code. SignSparK and its controls are scored on the 1{,}162 test clips of SignSparK's released fitting. Every row is compared with the reference of its own fitting, so no score mixes two fittings. The other rendition exists for the 756 clips whose sentence is also performed by a different signer in the test split.

\paragraph{Distance.} Joints are obtained from the SMPL-X parameters by forward kinematics. The body score uses 12 upper-body joints (neck, shoulders, elbows, wrists and five head joints) and the hand score 21 joints per hand; we report the mean of the two hands. The cost $c(i,j)$ between output frame $i$ and reference frame $j$ is the mean Euclidean distance over the scored joints after root alignment (\jpe{}) or after a similarity Procrustes alignment of the scored joints (\pajpe{}). \dtw{} uses the three standard steps, and the score of a clip is the accumulated cost along the optimal path without normalisation by its length, averaged over clips. It is therefore not expressed in a physical unit and is not comparable across corpora with different clip lengths. The output length is the system's own, predicted by SOKE and taken from the reference as an input by SignSparK. For a constant output, $c(i,j)$ does not depend on $i$, so the score is $\sum_j c(\cdot,j)$ for every output duration up to that of the reference. A constant pose therefore needs no information about the target, not even its duration.

\paragraph{\bt{}.} We use the public CSL-Daily pose-only checkpoint of \unisign{}, frozen, on keypoints produced by the adapter of Appendix~\ref{app:adapter}. BLEU-4 is the corpus-level score over characters and ROUGE-L the F-measure, both as in the evaluation code of \unisign{}.

\paragraph{SiBLEU and SiCLIP.} Both are our re-implementations of the metrics described in~\cite{madis2026}. SiBLEU is the corpus BLEU-4 between the token sequences that SOKE's released tokeniser assigns to the output and to the reference, for the body and for the hands (mean of left and right). SiCLIP is a contrastive sign--text model, a transformer over the motion parameters against frozen sentence embeddings~\cite{labse2022}, trained on the CSL-Daily training pairs of the respective fitting. We report sign-to-text R@1, the share of clips whose target sentence ranks first among the unique sentences of the test split.

\begin{table}[h]\centering\small
\caption{Control signals and what each takes from the reference of the sentence it is scored on.}
\label{tab:controls}
\begin{tabular}{@{}llll@{}}
\toprule
Control & Class & Linguistic content & Uses target \\
\midrule
still pose, training mean & negative & none & nothing \\
still pose, per-clip mean & negative & none & mean pose, duration \\
random training clip & negative & other sentence & nothing \\
wrong sentence & negative & other sentence & duration \\
damped reference, $\alpha$ & graded & degraded with $\alpha$ & all of it (oracle) \\
other rendition & positive & target sentence & nothing (another signer) \\
reference & positive & target sentence & is the target \\
\bottomrule
\end{tabular}
\end{table}

\paragraph{Controls.} Table~\ref{tab:controls} lists the controls. Damping is applied to the SMPL-X parameter vector of each fitting, $\tilde{x}_t=\bar{x}+\alpha\,(x_t-\bar{x})$ with $\bar{x}$ the mean over the frames of the clip. The training mean pose is the mean over all frames of the training split in the same parameterisation. The wrong sentence is, for each target, a random test clip with a different sentence, linearly time-scaled to the target duration. The random training clip is one fixed random draw per test clip, kept at its own duration. The other rendition is a random test clip of the same sentence by a different signer, at its own duration.

\paragraph{Interventions.} For the text swap, the input sentences are permuted across the test set so that every clip receives the sentence of another clip, and the output is scored against the original target. SOKE is conditioned on the sentence only, so the swap re-pairs its outputs without new generation. SignSparK is sampled again with the reference keyframes of the target and the swapped sentence.

\paragraph{Uncertainty.} Intervals are 95\% percentile intervals over 10{,}000 bootstrap resamples of the test clips, with corpus BLEU recomputed on every resample. Differences between rows of one fitting are computed on the same resamples. The intervals describe the variability due to the test sample. They do not cover variation between training runs or sampling seeds, since each system is evaluated from a single run.
}

%% file: sections/A_full.tex
{
\section{Full results and paired comparisons}
\label{app:full}
Table~\ref{tab:full} extends Table~\ref{tab:soke} with \jpe{}, ROUGE-L, SiBLEU and the intermediate damping levels, and gives the full intervals. Table~\ref{tab:paired} lists the paired differences behind the comparisons made in Section~\ref{sec:exp}.

\paragraph{SiBLEU and SiCLIP.} Two learnt metrics were proposed to capture the semantics that the distance misses~\cite{madis2026}: SiBLEU, which computes BLEU over the discrete motion tokens of a trained tokeniser, and SiCLIP, the retrieval accuracy of a contrastive sign--text model. Both are trained on the same corpora as \bt{} models and need the same anchors. For SiBLEU the reference scores $100$ by construction and so does its round-trip through the tokeniser, so neither is informative, whereas the positive control is. The same sentence by another signer obtains $3.6$ on the body and $7.4$ on the hands, the level of the negative controls, so SiBLEU measures token identity with one performance and does not recognise correct signing. SiCLIP behaves like \bt{}. The other rendition retrieves its sentence as often as the reference ($53.5$ against $53.9$), the negative controls stay below $5$, and the tokeniser round-trip ($18.6$) and SOKE ($17.0$) lie far below the ceiling.

\begin{table}[h]\centering
\caption{All rows and metrics on the CSL-Daily test split, with 95\% bootstrap intervals.}
\label{tab:full}
\resizebox{\linewidth}{!}{\input{tables/full_results}}
\end{table}

\begin{table}[h]\centering
\caption{Paired differences between rows of one fitting, on the clips both rows cover (95\% intervals on the same bootstrap resamples).}
\label{tab:paired}
\resizebox{\linewidth}{!}{\input{tables/paired}}
\end{table}
}

%% file: tables/full_results.tex
\begin{tabular}{@{}l@{\hskip 4pt}r@{\hskip 4pt}r@{\hskip 6pt}lll@{\hskip 6pt}rr@{\hskip 6pt}lr@{\hskip 6pt}l@{}}
\toprule
 & & & \multicolumn{3}{c}{DTW $\downarrow$} & \multicolumn{2}{c}{SiBLEU-4 $\uparrow$} & \multicolumn{2}{c}{\bt{} $\uparrow$} & SiCLIP $\uparrow$ \\
Row & $n$ & len & PA body & JPE body & PA hands & body & hands & BLEU-4 & ROUGE-L & s$\to$t R@1 \\
\midrule
\multicolumn{11}{@{}l}{\emph{SOKE's fitting}} \\
reference & 1176 & 1.00 & 0.00 {\tiny[0.00, 0.00]} & 0.00 & 0.00 {\tiny[0.00, 0.00]} & 100.0 & 100.0 & 22.4 {\tiny[21.1, 23.6]} & 50.9 & 53.9 {\tiny[51.0, 56.8]} \\
other rendition & 756 & 1.00 & 5.32 {\tiny[5.17, 5.48]} & 6.22 & 1.21 {\tiny[1.17, 1.25]} & 3.6 & 7.4 & 22.2 {\tiny[20.7, 23.7]} & 51.2 & 53.5 {\tiny[49.9, 57.1]} \\
damped reference, $\alpha{=}0.75$ & 1176 & 1.00 & 1.29 {\tiny[1.25, 1.32]} & 1.38 & 0.42 {\tiny[0.41, 0.43]} & 48.1 & 30.8 & 18.7 {\tiny[17.5, 19.8]} & 45.8 & 47.4 {\tiny[44.6, 50.3]} \\
damped reference, $\alpha{=}0.5$ & 1176 & 1.00 & 2.57 {\tiny[2.51, 2.64]} & 2.76 & 0.85 {\tiny[0.83, 0.87]} & 17.0 & 7.8 & 4.7 {\tiny[4.1, 5.4]} & 24.4 & 26.4 {\tiny[23.9, 29.0]} \\
damped reference, $\alpha{=}0.25$ & 1176 & 1.00 & 3.85 {\tiny[3.75, 3.94]} & 4.13 & 1.26 {\tiny[1.23, 1.30]} & 4.3 & 2.6 & 0.3 {\tiny[0.2, 0.5]} & 14.4 & 7.3 {\tiny[5.9, 8.9]} \\
damped reference, $\alpha{=}0.1$ & 1176 & 1.00 & 4.60 {\tiny[4.48, 4.71]} & 4.94 & 1.50 {\tiny[1.47, 1.54]} & 1.9 & 1.7 & 0.2 {\tiny[0.1, 0.3]} & 14.0 & 5.0 {\tiny[3.8, 6.3]} \\
tokeniser round-trip of the reference & 1176 & 1.00 & 3.69 {\tiny[3.61, 3.77]} & 4.14 & 0.78 {\tiny[0.76, 0.79]} & 100.0 & 100.0 & 4.8 {\tiny[4.1, 5.4]} & 23.5 & 18.6 {\tiny[16.4, 20.8]} \\
SOKE & 1176 & 0.87 & 6.03 {\tiny[5.90, 6.16]} & 6.80 & 1.55 {\tiny[1.52, 1.59]} & 2.2 & 4.4 & 3.0 {\tiny[2.6, 3.5]} & 21.2 & 17.0 {\tiny[14.9, 19.2]} \\
SOKE, input sentence swapped & 1176 & 0.87 & 7.25 {\tiny[7.12, 7.39]} & 8.05 & 2.01 {\tiny[1.97, 2.04]} & 0.5 & 1.8 & 0.1 {\tiny[0.1, 0.2]} & 12.7 & 0.1 {\tiny[0.0, 0.3]} \\
still pose, per-clip mean & 1176 & 1.00 & 5.09 {\tiny[4.96, 5.22]} & 5.47 & 1.66 {\tiny[1.62, 1.70]} & 1.4 & 1.6 & 0.1 {\tiny[0.1, 0.1]} & 13.9 & 4.3 {\tiny[3.2, 5.5]} \\
still pose, training mean & 1176 & 1.00 & 6.11 {\tiny[5.97, 6.25]} & 6.72 & 1.85 {\tiny[1.80, 1.89]} & 0.0 & 0.3 & 0.0 {\tiny[0.0, 0.0]} & 13.4 & 0.3 {\tiny[0.1, 0.7]} \\
wrong sentence & 1176 & 1.00 & 7.53 {\tiny[7.36, 7.71]} & 8.37 & 2.07 {\tiny[2.02, 2.11]} & 0.9 & 1.8 & 0.3 {\tiny[0.1, 0.5]} & 12.8 & 0.1 {\tiny[0.0, 0.3]} \\
random training clip & 1176 & 0.95 & 7.85 {\tiny[7.69, 8.00]} & 8.75 & 2.12 {\tiny[2.08, 2.16]} & 0.6 & 1.3 & 0.2 {\tiny[0.1, 0.2]} & 11.9 & 0.2 {\tiny[0.0, 0.4]} \\
\midrule
\multicolumn{11}{@{}l}{\emph{SignSparK's fitting}} \\
reference & 1162 & 1.00 & 0.00 {\tiny[0.00, 0.00]} & 0.00 & 0.00 {\tiny[0.00, 0.00]} & -- & 100.0 & 18.9 {\tiny[17.7, 20.0]} & 46.4 & 50.9 {\tiny[47.9, 53.7]} \\
other rendition & 746 & 1.00 & 5.35 {\tiny[5.20, 5.51]} & 7.38 & 1.24 {\tiny[1.20, 1.28]} & -- & 20.2 & 18.7 {\tiny[17.3, 20.1]} & 46.4 & 52.1 {\tiny[48.6, 55.7]} \\
damped reference, $\alpha{=}0.75$ & 1162 & 1.00 & 1.11 {\tiny[1.08, 1.14]} & 1.21 & 0.36 {\tiny[0.35, 0.37]} & -- & 58.0 & 15.9 {\tiny[14.8, 17.0]} & 41.9 & 43.0 {\tiny[40.2, 45.9]} \\
damped reference, $\alpha{=}0.5$ & 1162 & 1.00 & 2.31 {\tiny[2.25, 2.37]} & 2.48 & 0.75 {\tiny[0.73, 0.77]} & -- & 36.4 & 4.8 {\tiny[4.2, 5.5]} & 24.1 & 26.0 {\tiny[23.5, 28.6]} \\
damped reference, $\alpha{=}0.25$ & 1162 & 1.00 & 3.55 {\tiny[3.46, 3.64]} & 3.78 & 1.17 {\tiny[1.14, 1.20]} & -- & 24.2 & 0.5 {\tiny[0.2, 0.7]} & 14.5 & 7.4 {\tiny[5.9, 9.0]} \\
damped reference, $\alpha{=}0.1$ & 1162 & 1.00 & 4.28 {\tiny[4.17, 4.39]} & 4.55 & 1.41 {\tiny[1.37, 1.45]} & -- & 19.3 & 0.3 {\tiny[0.1, 0.5]} & 14.1 & 4.4 {\tiny[3.3, 5.6]} \\
SignSparK, text + ref.\ keyframes & 1162 & 1.00 & 0.96 {\tiny[0.93, 0.99]} & 1.13 & 0.36 {\tiny[0.35, 0.37]} & -- & 54.1 & 15.8 {\tiny[14.7, 16.8]} & 42.3 & 44.3 {\tiny[41.5, 47.2]} \\
SignSparK, swapped text + ref.\ keyframes & 1162 & 1.00 & 0.97 {\tiny[0.93, 1.00]} & 1.13 & 0.36 {\tiny[0.35, 0.37]} & -- & 54.1 & 15.5 {\tiny[14.5, 16.5]} & 42.0 & 44.5 {\tiny[41.7, 47.4]} \\
SignSparK, text only & 1162 & 1.00 & 7.04 {\tiny[6.87, 7.20]} & 8.41 & 2.15 {\tiny[2.10, 2.19]} & -- & 10.4 & 0.2 {\tiny[0.1, 0.3]} & 13.1 & 0.2 {\tiny[0.0, 0.4]} \\
still pose, per-clip mean & 1162 & 1.00 & 4.76 {\tiny[4.64, 4.88]} & 5.06 & 1.57 {\tiny[1.53, 1.61]} & -- & 17.4 & 0.2 {\tiny[0.1, 0.3]} & 14.0 & 4.0 {\tiny[2.9, 5.1]} \\
still pose, training mean & 1162 & 1.00 & 5.81 {\tiny[5.67, 5.95]} & 6.79 & 1.84 {\tiny[1.79, 1.88]} & -- & 11.1 & 0.0 {\tiny[0.0, 0.0]} & 14.2 & 0.3 {\tiny[0.1, 0.7]} \\
wrong sentence & 1162 & 1.00 & 7.46 {\tiny[7.28, 7.64]} & 8.97 & 2.12 {\tiny[2.07, 2.16]} & -- & 11.6 & 0.2 {\tiny[0.1, 0.3]} & 12.8 & 0.1 {\tiny[0.0, 0.3]} \\
\bottomrule
\end{tabular}

%% file: tables/paired.tex
\begin{tabular}{@{}llrlllc@{}}
\toprule
 & & & \multicolumn{2}{c}{$\Delta$ \pajpe{} ($A-B$)} & $\Delta$ BT BLEU-4 & $A$ closer than $B$ \\
$A$ & $B$ & $n$ & body & hands & ($A-B$) & (body, \% of clips) \\
\midrule
still pose, per-clip mean & SOKE & 1176 & $-0.94$ {\tiny[$-1.02$, $-0.86$]} & $+0.10$ {\tiny[$+0.08$, $+0.13$]} & $-2.9$ {\tiny[$-3.4$, $-2.5$]} & 76 \\
still pose, training mean & SOKE & 1176 & $+0.08$ {\tiny[$+0.00$, $+0.16$]} & $+0.29$ {\tiny[$+0.27$, $+0.31$]} & $-3.0$ {\tiny[$-3.5$, $-2.5$]} & 48 \\
damped reference, $\alpha{=}0.25$ & SOKE & 1176 & $-2.18$ {\tiny[$-2.26$, $-2.11$]} & $-0.29$ {\tiny[$-0.31$, $-0.27$]} & $-2.7$ {\tiny[$-3.2$, $-2.2$]} & 97 \\
random training clip & SOKE & 1176 & $+1.81$ {\tiny[$+1.67$, $+1.96$]} & $+0.57$ {\tiny[$+0.53$, $+0.60$]} & $-2.9$ {\tiny[$-3.4$, $-2.4$]} & 22 \\
wrong sentence & SOKE & 1176 & $+1.50$ {\tiny[$+1.39$, $+1.62$]} & $+0.52$ {\tiny[$+0.49$, $+0.54$]} & $-2.7$ {\tiny[$-3.2$, $-2.2$]} & 20 \\
other rendition & still pose, per-clip mean & 756 & $-0.03$ {\tiny[$-0.13$, $+0.06$]} & $-0.52$ {\tiny[$-0.55$, $-0.49$]} & $+22.1$ {\tiny[$+20.6$, $+23.6$]} & 53 \\
SOKE, input sentence swapped & SOKE & 1176 & $+1.22$ {\tiny[$+1.11$, $+1.33$]} & $+0.45$ {\tiny[$+0.42$, $+0.48$]} & $-2.9$ {\tiny[$-3.4$, $-2.4$]} & 28 \\
SOKE, input sentence swapped & wrong sentence & 1176 & $-0.28$ {\tiny[$-0.42$, $-0.14$]} & $-0.06$ {\tiny[$-0.10$, $-0.03$]} & $-0.2$ {\tiny[$-0.4$, $-0.0$]} & 56 \\
SOKE & tokeniser round-trip & 1176 & $+2.34$ {\tiny[$+2.26$, $+2.42$]} & $+0.78$ {\tiny[$+0.76$, $+0.80$]} & $-1.7$ {\tiny[$-2.4$, $-1.1$]} & 1 \\
SignSparK (kf, swapped text) & SignSparK (kf) & 1162 & $+0.00$ {\tiny[$+0.00$, $+0.01$]} & $+0.00$ {\tiny[$-0.00$, $+0.00$]} & $-0.3$ {\tiny[$-0.7$, $+0.1$]} & 44 \\
SignSparK (kf) & damped reference, $\alpha{=}0.75$ & 1162 & $-0.15$ {\tiny[$-0.17$, $-0.12$]} & $+0.01$ {\tiny[$-0.00$, $+0.01$]} & $-0.1$ {\tiny[$-0.9$, $+0.7$]} & 72 \\
SignSparK, text only & wrong sentence & 1162 & $-0.42$ {\tiny[$-0.51$, $-0.34$]} & $+0.03$ {\tiny[$+0.01$, $+0.05$]} & $-0.0$ {\tiny[$-0.2$, $+0.1$]} & 62 \\
SignSparK, text only & still pose, per-clip mean & 1162 & $+2.28$ {\tiny[$+2.20$, $+2.35$]} & $+0.58$ {\tiny[$+0.56$, $+0.60$]} & $-0.0$ {\tiny[$-0.2$, $+0.1$]} & 0 \\
\bottomrule
\end{tabular}

%% file: sections/A_soke.tex
{
\section{SOKE re-implementation}
\label{app:soke}
The authors of SOKE released the tokeniser but not the language model, so we re-implemented and trained the model following the paper, on the same three corpora and without the retrieval module. Table~\ref{tab:soke_repro} compares it with the reported numbers under the published convention on the full test splits. The re-implementation improves on the reported configuration without retrieval on all three corpora and is on par with the reported full model: it is better on CSL-Daily and Phoenix-2014T, and on How2Sign it is $0.11$ worse on the body and $0.08$ better on the hands. Table~\ref{tab:soke_epochs} follows the re-implementation along training on CSL-Daily. From epoch 49 to epoch 149 the body distance improves from $6.33$ to $6.03$ as the outputs become shorter (length ratio $0.95$ to $0.87$), while \bt{} does not improve ($3.7$ to $3.0$ BLEU-4).

\begin{table}[h]\centering\small
\caption{\pajpe{} body / hands of SOKE as reported and as re-implemented by us, on the full test splits.}
\label{tab:soke_repro}
\begin{tabular}{@{}lccc@{}}
\toprule
 & CSL-Daily & How2Sign & Phoenix-2014T \\
\midrule
SOKE, reported, with retrieval~\cite{soke2025} & 6.24 / 1.71 & 6.82 / 2.35 & 4.77 / 1.38 \\
SOKE, reported, without retrieval~\cite{soke2025} & 7.58 / 2.17 & 7.91 / 3.10 & 6.16 / 1.85 \\
Our re-implementation, without retrieval & 6.03 / 1.55 & 6.93 / 2.27 & 4.69 / 1.31 \\
\bottomrule
\end{tabular}
\end{table}

\begin{table}[h]\centering\small
\caption{The SOKE re-implementation along training (CSL-Daily test, 95\% intervals).}
\label{tab:soke_epochs}
\input{tables/soke_epochs}
\end{table}
}

%% file: tables/soke_epochs.tex
\begin{tabular}{@{}rrllll@{}}
\toprule
Epoch & len & PA body $\downarrow$ & PA hands $\downarrow$ & BT BLEU-4 $\uparrow$ & SiCLIP R@1 $\uparrow$ \\
\midrule
49 & 0.95 & 6.33 {\tiny[6.19, 6.48]} & 1.62 {\tiny[1.59, 1.66]} & 3.7 {\tiny[3.1, 4.3]} & 14.5 {\tiny[12.5, 16.6]} \\
59 & 0.92 & 6.17 {\tiny[6.03, 6.30]} & 1.61 {\tiny[1.57, 1.64]} & 2.7 {\tiny[2.3, 3.2]} & 13.0 {\tiny[11.0, 15.0]} \\
89 & 0.86 & 5.98 {\tiny[5.84, 6.11]} & 1.55 {\tiny[1.51, 1.58]} & 3.0 {\tiny[2.6, 3.5]} & 15.3 {\tiny[13.3, 17.4]} \\
149 & 0.87 & 6.03 {\tiny[5.90, 6.16]} & 1.55 {\tiny[1.52, 1.59]} & 3.0 {\tiny[2.6, 3.5]} & 17.0 {\tiny[14.9, 19.2]} \\
\bottomrule
\end{tabular}

%% file: sections/A_fromscratch.tex
\section{A self-trained \bt{} model}
\label{app:fromscratch}
To audit the common practice, we train a translation model from scratch on How2Sign~\cite{how2sign2021} following~\cite{progressive2020}. Its ceiling on the reference is $4.25$ BLEU-4. Within that range a frozen body retains almost half of the ceiling and a quarter-amplitude copy of the reference - half of it, where the shared model spreads the same controls from $22.4$ down to $0.1$ on CSL-Daily. The scores are also unstable. Retraining the same model moves the control scores by up to $0.8$ BLEU-4, a third of the whole range, and the same architecture trained on a different ASL corpus scores near zero on every control while still reading the reference. Such a model rewards the phrasing of its training corpus rather than the high-quality signing and the produced scores cannot be compared to other works.

%% file: sections/A_h2s.tex
{
\section{A second corpus: How2Sign}
\label{app:h2s}
We repeat the SOKE block on How2Sign~\cite{how2sign2021}, the second corpus of the model, on $2{,}308$ test clips in SOKE's fitting, back-translated with the public How2Sign checkpoint of \unisign{} through an adapter calibrated for this fitting and scored with word-level BLEU-4 (Table~\ref{tab:h2s}). As on CSL-Daily, a motionless body scores better on the distance than SOKE, and here by a wider margin. A body frozen in its per-clip mean pose ($3.61$) or in the training mean pose ($5.24$) is closer to the reference than SOKE ($6.93$), on $100\%$ and $86\%$ of the clips, and both also score better on the hands. Swapping the input sentence raises SOKE's distance to $8.11$, so its output depends on the sentence here as well.

The content axis is coarser. The ceiling through the adapter is $6.9$ BLEU-4, against about $15$ for detections on the real videos, and below it nothing is separated: SOKE ($0.74$), the tokeniser round-trip of the reference ($0.75$), the still poses ($0.79$, $0.87$) and the wrong sentence ($0.68$) have overlapping intervals. By the reading of Section~\ref{sec:protocol}, a score inside the range of the negative controls under a low ceiling is uninformative. On this corpus the findings on the distance transfer, while the shared model cannot show whether SOKE, or even its tokeniser, preserves the sentence.

\begin{table}[h]\centering\small
\caption{The SOKE block of Table~\ref{tab:soke} on the How2Sign test split (SOKE's fitting, 95\% intervals).}
\label{tab:h2s}
\resizebox{\linewidth}{!}{\input{tables/h2s}}
\end{table}
}

%% file: tables/h2s.tex
\begin{tabular}{@{}llrllll@{}}
\toprule
 & & & \multicolumn{2}{c}{\pajpe{} $\downarrow$} & \multicolumn{2}{c}{\bt{} $\uparrow$} \\
Row & Class & len & body & hands & BLEU-4 & \% ceil. \\
\midrule
reference & positive & 1.00 & 0.00 & 0.00 & 6.85 {\tiny[6.35, 7.37]} & 100 \\
damped reference, $\alpha{=}0.25$ & graded & 1.00 & 2.72 {\tiny[2.62, 2.82]} & 1.41 {\tiny[1.37, 1.46]} & 0.53 {\tiny[0.39, 0.65]} & 8 \\
tokeniser round-trip of the reference & repr. & 1.00 & 4.03 {\tiny[3.92, 4.14]} & 1.07 {\tiny[1.04, 1.10]} & 0.75 {\tiny[0.59, 0.91]} & 11 \\
SOKE & system & 0.92 & 6.93 {\tiny[6.73, 7.13]} & 2.27 {\tiny[2.21, 2.33]} & 0.74 {\tiny[0.58, 0.89]} & 11 \\
SOKE, input sentence swapped & interv. & 0.92 & 8.11 {\tiny[7.93, 8.30]} & 2.67 {\tiny[2.61, 2.73]} & 0.35 {\tiny[0.23, 0.46]} & 5 \\
still pose, per-clip mean & negative & 1.00 & 3.61 {\tiny[3.48, 3.74]} & 1.86 {\tiny[1.80, 1.92]} & 0.79 {\tiny[0.63, 0.94]} & 11 \\
still pose, training mean & negative & 1.00 & 5.24 {\tiny[5.09, 5.40]} & 2.11 {\tiny[2.05, 2.17]} & 0.87 {\tiny[0.71, 1.03]} & 13 \\
wrong sentence & negative & 1.00 & 7.22 {\tiny[7.00, 7.44]} & 2.55 {\tiny[2.48, 2.63]} & 0.68 {\tiny[0.51, 0.84]} & 10 \\
\bottomrule
\end{tabular}

%% file: sections/A_supplementary.tex
\section{Keypoint adapter for \bt{}}
\label{app:adapter}
\unisign{} reads 2D whole-body detections in the COCO-WholeBody layout (133 keypoints with detector confidences), whereas every row of the audit is a sequence of SMPL-X bodies. The adapter turns SMPL-X joints into what the detector would have reported for a video of that body. It is one fixed, deterministic function for every system, calibrated once per ground-truth source on \emph{training} clips against real detections of the same videos, and it carries no per-clip information, so it cannot manufacture content. The translation model stays frozen, and the ceiling of each ground-truth source is its reference passed through the adapter.

\begin{figure}[h]\centering
\includegraphics[width=\linewidth]{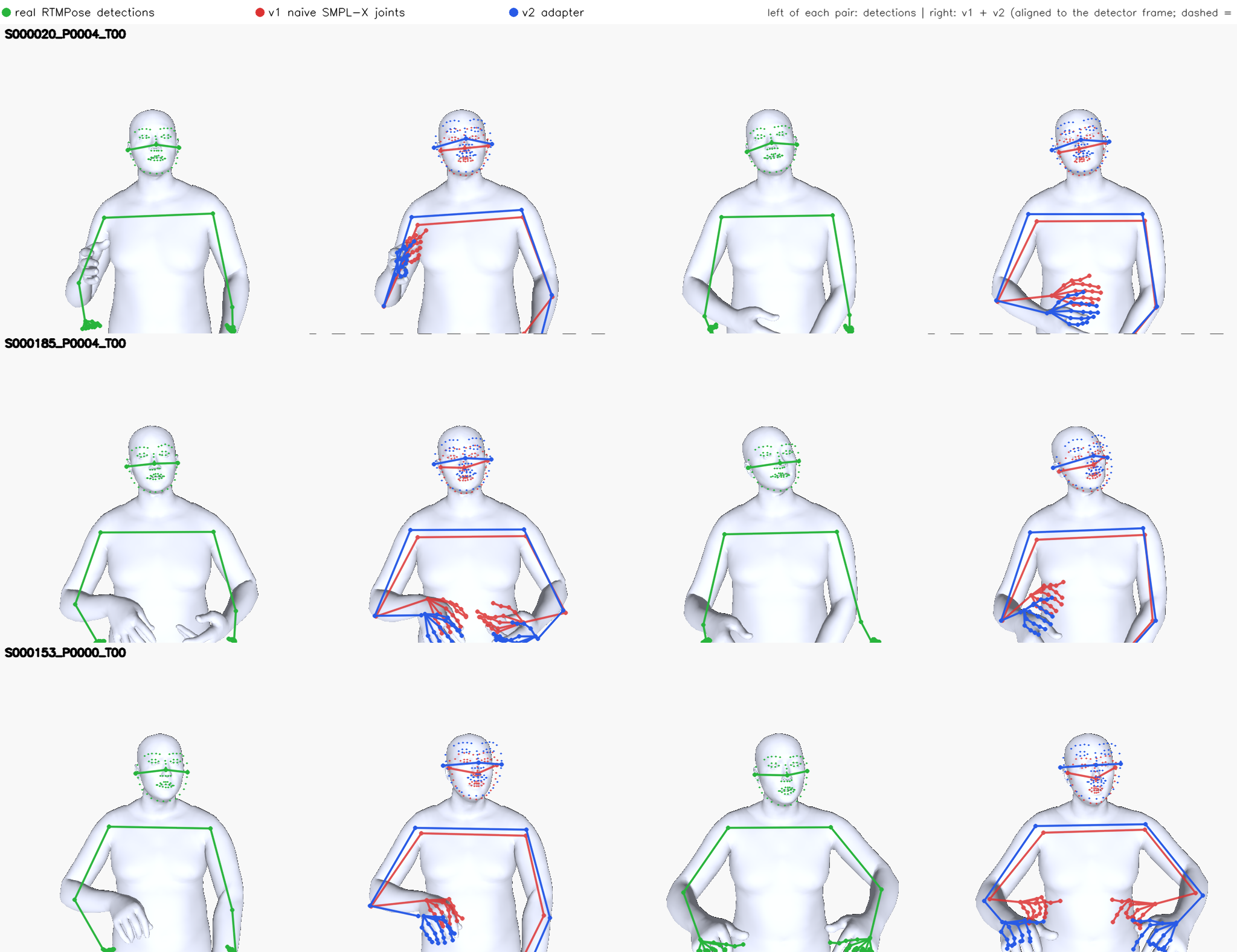}
\caption{Real detections (green), naive mapping (red) and released adapter (blue) on the same frames, in the detector's image frame. The naive mapping places full-size hands below the image and shrinks forward-held hands; the adapter follows the detector's geometry and border behaviour.}
\label{fig:adapter}
\end{figure}

A naive mapping, which assigns each keypoint the SMPL-X joint of the same name, projects with one weak-perspective camera and uses corpus-mean confidences, loses about a third of the model's reading: ground truth back-translates to 17.1 BLEU-4 where the real detections of the same clips reach 25.2. Four systematic differences between a model joint and a detected keypoint account for the loss, and the released adapter corrects each with a component that remains a fixed function of the body. \emph{Perspective.} A pinhole camera at a calibrated distance magnifies parts held towards the camera, as the hands are in signing. \emph{Joint definitions.} A local linear regressor, fitted by ridge regression, re-expresses every keypoint as an affine combination of the joints of its own part, in the manner of the joint regressor of SMPL itself. \emph{Frame bounds.} Projected keypoints are clipped to the image, since a detector reports nothing outside it. \emph{Confidences.} A per-keypoint gradient-boosted regressor predicts the detector confidence from the projected geometry. Nothing is fitted on system outputs or on the test split. The remaining gap to real detections comes from frame-specific hand-rotation disagreements between fitted bodies and detections, which no fixed mapping can correct. Table~\ref{tab:adapter} shows that ceilings rise for every ground-truth source, negative controls stay at the floor, and the order of systems is unchanged. The row labelled Ours is a third fitting of the same clips, produced by our own SMPL-X pipeline and used only in this comparison. Figure~\ref{fig:adapter} illustrates the mappings.

\begin{table}[h]\centering\small
\caption{\bt{} (\unisign{}, BLEU-4) through the naive and the released adapter, on the 248-clip CSL-Daily test subset used for calibration checks. Real detections of the same clips give 25.2.}
\label{tab:adapter}
\begin{tabular}{llrr}
\toprule
Ground truth & Row & naive & released \\
\midrule
SOKE & reference & 21.7 & 22.5 \\
     & tokeniser round-trip of the reference & 4.3 & 4.9 \\
     & SOKE & 3.0 & 2.9 \\
     & damped $\alpha{=}0.25$ / still / wrong sentence & 0.3 / 0.2 / 0.4 & 0.3 / 0.1 / 0.4 \\
\midrule
SignSparK & reference & 14.9 & 19.5 \\
     & SignSparK, text + keyframes & 11.9 & 15.6 \\
     & SignSparK, text only & 0.2 & 0.2 \\
     & damped $\alpha{=}0.25$ / still / wrong sentence & 0.3 / 0.1 / 0.5 & 0.7 / 0.3 / 0.7 \\
\midrule
Ours & reference & 17.1 & 22.0 \\
     & other rendition, same sentence & 16.2 & 19.9 \\
     & nearest-caption retrieval & 11.3 & 11.9 \\
     & damped $\alpha{=}0.25$ / still / wrong sentence & 0.6 / 0.2 / 0.2 & 0.4 / 0.1 / 0.2 \\
\bottomrule
\end{tabular}
\end{table}

%% file: sections/A_qualitative.tex
\section{Qualitative example}
\label{app:qual}
\begin{figure}[p]\centering
\includegraphics[width=\linewidth,height=0.88\textheight,keepaspectratio]{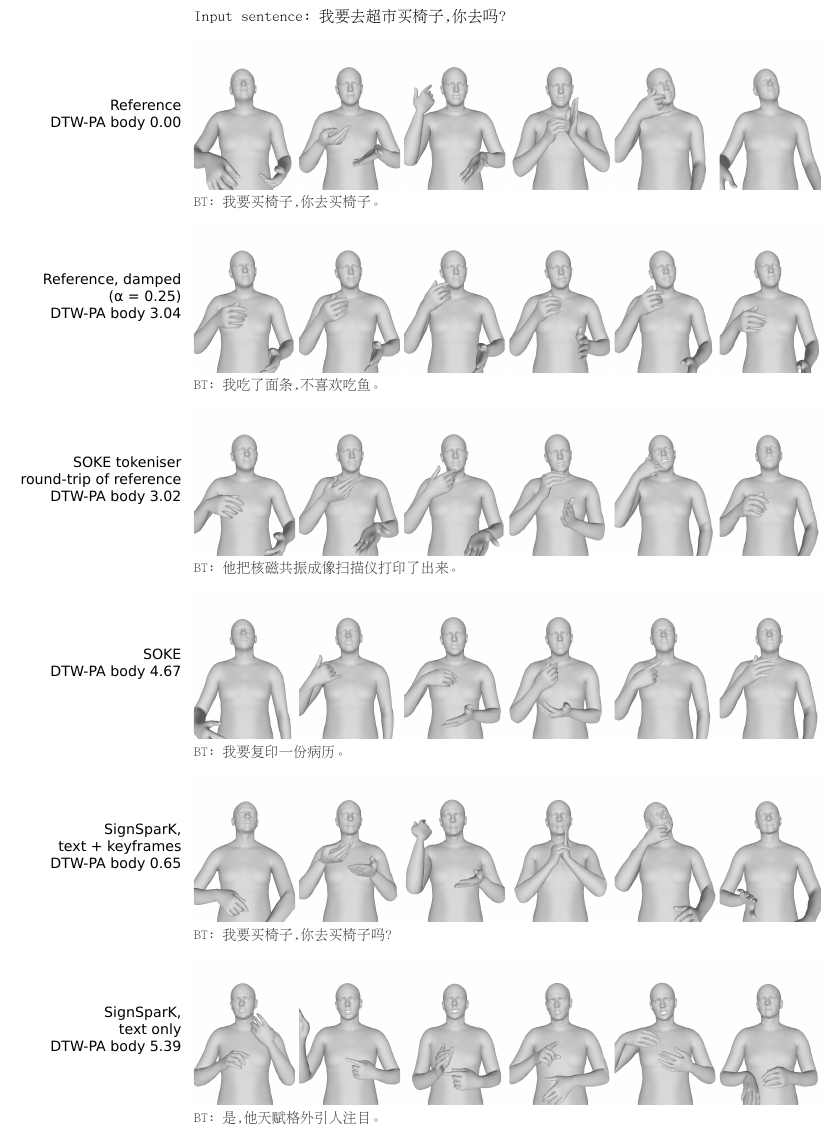}
\caption{Rendered SMPL-X meshes at six equally spaced moments of a test sample duration. From top to bottom, the rows show the reference motion, the reference damped to $25\%$ amplitude, the reference encoded and decoded through SOKE's tokeniser, SOKE, SignSparK with reference keyframes and SignSparK with text only. The number left of each row is its per-clip body \pajpe{}, and the text below it is the sentence the shared translation model recovers, with the input sentence at the top.}
\label{fig:qual}
\end{figure}

Figure~\ref{fig:qual} renders one CSL-Daily test clip for the rows of Table~\ref{tab:soke} that matter most for the reading in Section~\ref{sec:cases}, together with each row's per-clip distance and the sentence the shared translation model recovers from it. The damped reference and the tokeniser round-trip keep the body close to the reference and obtain low distances, yet the translation model reads a different sentence from both. SOKE produces plausible signing whose distance is worse than the damped reference and whose \bt{} is unrelated to the input. SignSparK with keyframes follows the reference frame by frame and back-translates to nearly the input sentence, while the same weights without keyframes produce signing that the model reads as a different sentence.

%% file: sections/A_limitations.tex
\section{Limitations}
\label{app:limitations}
Our audit covers two systems, with its main results on one corpus and a second corpus in Appendix~\ref{app:h2s}. Its conclusions therefore concern how the two metrics behave on these corpora, and they are not a ranking of SLP systems. The controls form a finite set, and the range of their scores is specific to a metric, a corpus and a fitting, so they show that a score can be reached without the intended content and do not prove that every output with that score lacks it. Two of them, the damped reference and the per-clip still pose, are built from the reference and should be read as stress tests of the metrics, and the other-signer rendition exists only where several signers perform the same sentence.

A second limitation is the evaluator, a translation model that reads SMPL-X output through an adapter, neither of which is perfect. We therefore report the ceiling, the amount the model reads from correct signing, and a \bt{} score is meaningful only relative to it. A score at the level of the negative controls means that this model recovers nothing, not that a signer would, and we did not run a human evaluation. Its errors are the same for every system, which makes scores comparable across papers, but the protocol calibrates the existing metrics and does not replace human judgement.

%% file: sections/A_acknowledgements.tex
\section{Acknowledgements}
This work was supported by EPSRC grant APP24554 (SignGPT EP/Z535370/1), EPSRC grant APP78083 (UMCS UKRI3927) and through funding from Google.org via the AI for Global Goals scheme. The authors acknowledge the use of Isambard-AI National AI Research Resource (AIRR) funded by UK DSIT via UKRI and STFC [ST/AIRR/I-A-I/1023]. This work reflects only the authors' views and the funders are not responsible for any use that may be made of the information it contains.